\documentclass[letterpaper]{article} % DO NOT CHANGE THIS
\usepackage{aaai2027} % DO NOT CHANGE THIS
\usepackage[hyphens]{url} % DO NOT CHANGE THIS
\usepackage{graphicx} % DO NOT CHANGE THIS
\usepackage{natbib} % DO NOT CHANGE THIS AND DO NOT ADD OPTIONS
\usepackage{caption} % DO NOT CHANGE THIS AND DO NOT ADD OPTIONS
\usepackage{booktabs}
\usepackage{multirow}
\usepackage{amsmath,amssymb,amsfonts}
\usepackage{array}
\usepackage{colortbl}
\definecolor{fohrow}{gray}{0.93}
\newcolumntype{L}[1]{>{\raggedright\arraybackslash}p{#1}}
\newcommand{\foh}{Fresh-or-Hold}
\newcommand{\method}{FoH}

\title{Do 3D Molecular Samplers Need a Neural Network Output at Every Step?}
\providecommand{\corresponding}{\textsuperscript{*}}
\author{Xudong Xu, Jiawen Zou, Jiaqi Wang, Anqi Yu, Zhongyao Wang,\linebreak
Dayi Song, Ri Cheng, Chenxi Ma\corresponding, Weimin Tan\corresponding, Bo Yan\corresponding}
\affiliations{
College of Computer Science and Artificial Intelligence, Shanghai Key Laboratory of Intelligent Information Processing\\
Fudan University, Shanghai, China\\
xdxu25@m.fudan.edu.cn, cxma@fudan.edu.cn, wmtan@fudan.edu.cn, byan@fudan.edu.cn
}

\begin{document}
\maketitle

\begin{abstract}
Sampling from pretrained 3D molecular diffusion and flow-matching models typically requires a fresh neural network output at every sampling step. However, this couples relatively inexpensive state updates with costly fresh-output computations, forcing both to occur at the same frequency. Inspired by multirate integration, we investigate whether fresh-output computation and state updates can instead be scheduled at different rates. We present Fresh-or-Hold (FoH), a training-free inference method that decouples these two operations. Using trajectories generated by the unmodified sampler, FoH selects a fixed subset of sampling steps at which to compute fresh model outputs. During sampling, FoH computes a fresh model output only at the selected steps and reuses the most recent output at the remaining steps, while retaining every state update of the unmodified sampler. FoH requires neither retraining nor modifications to the model architecture or update rule. Across five molecular generators, FoH reduces fresh-output computations by 24.0--66.8\% on QM9 and 22.6--60.0\% on GEOM-Drugs, with a mean absolute change of 0.52 percentage points in the corresponding primary molecular-quality metrics. FoH also provides additional efficiency gains when combined with GAGA, indicating that FoH constitutes a complementary axis for accelerating 3D molecular generation.

\end{abstract}

\section{Introduction}
Recently, diffusion and flow-matching models have demonstrated impressive performance in 3D molecular generation. Starting from a simple prior distribution, their samplers generate molecular structures through iterative denoising or vector-field integration~\citep{hoogeboom2022equivariant,xu2023geometric,Irwin2024SemlaFlowE}. The corresponding generative trajectories are often discretized into hundreds or even thousands of sampling steps to maintain generation quality. The resulting computational demand has become a key limitation, especially for large-scale 3D molecular generation.

To improve sampling efficiency, common approaches follow two main directions. General-purpose methods, such as DDIM and DPM-Solver, accelerate generation by reducing the number of sampling steps through alternative sampling processes or dedicated ODE solvers~\citep{song2020ddim,lu2022dpmsolver}. Although effective in image generation, aggressive step reduction can introduce a quality--efficiency trade-off when directly applied to 3D molecular generation~\citep{qu2025gaga}. Domain-specialized methods, such as GAGA and MolTD, instead exploit properties specific to molecular generation, including early Gaussianity and distinct stages of the sampling trajectory~\citep{qu2025gaga,zhang2026accelerating}. These methods better account for molecular trajectory properties, but achieve efficiency by truncating trajectories, altering prior distributions, or introducing specialized training objectives. Despite their differences, both directions primarily accelerate generation by shortening or modifying the original sampling process. Together, these studies provide evidence that standard molecular sampling trajectories contain exploitable computational redundancy.

\begin{figure*}[t]
\centering
\includegraphics[width=\textwidth]{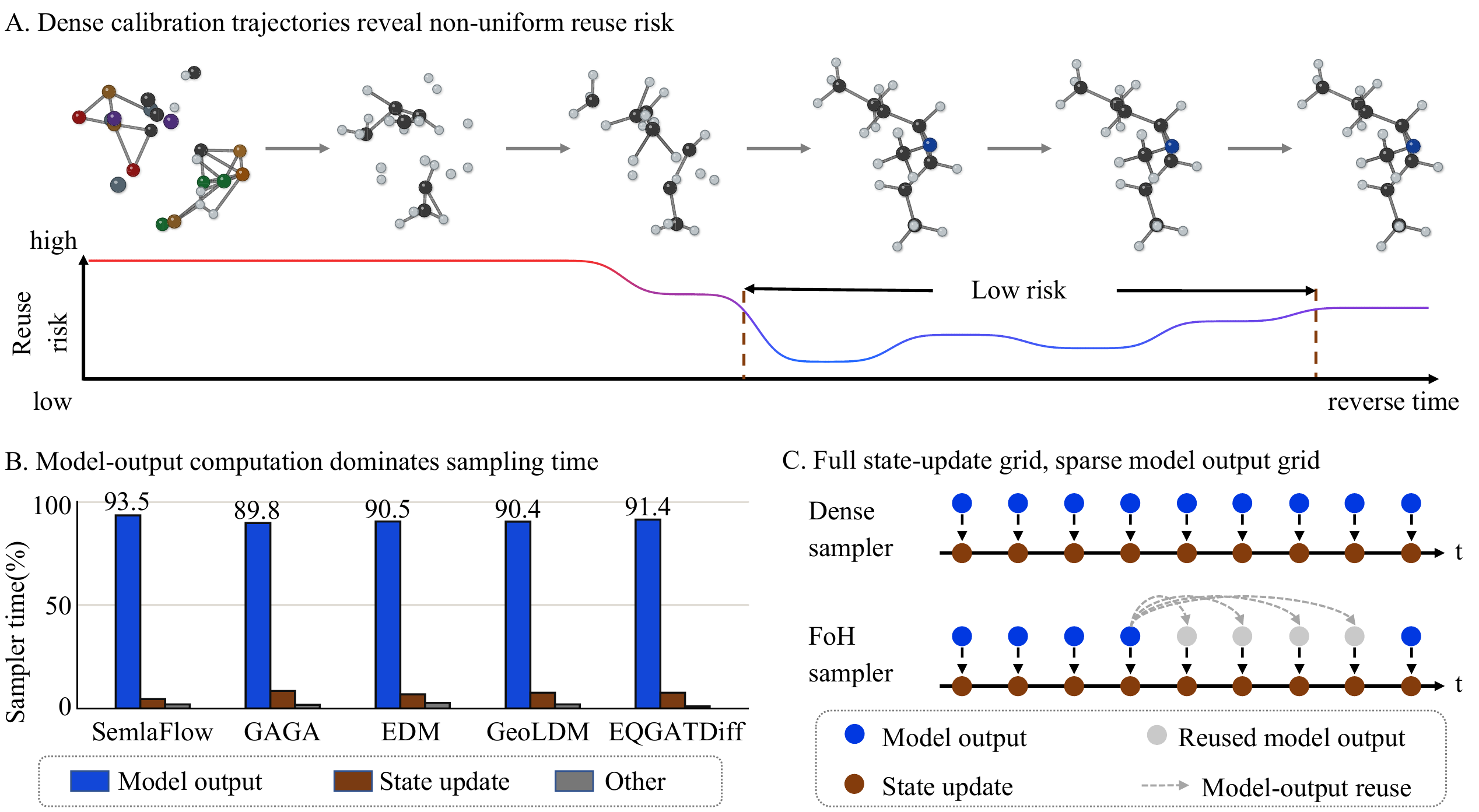}
  \caption{Overview of \foh{}. (A) Calibration trajectories generated by the unmodified sampler show that molecular-state changes and the estimated risk of reusing model outputs vary across sampling steps, identifying candidate steps for output reuse. (B) Direct timing measurements show that computing fresh model outputs dominates sampling time for the evaluated QM9 models, motivating fewer such computations. (C) \foh{} retains the complete sequence of state updates but computes a fresh model output only at selected steps; at the remaining steps, it reuses the most recent output.}
  \label{fig:f1}
\end{figure*}

This insight motivates us to ask whether such redundancy can be exploited at the level of individual operations within each sampling step. A standard diffusion or flow-matching sampling step involves two core operations: fresh-output computation and state update. These operations are typically performed at the same frequency, implicitly assuming that every state update requires a freshly computed model output. Yet their computational costs are highly asymmetric: in the models examined here, computing a fresh neural network output dominates the per-step runtime, whereas the state update is comparatively inexpensive (Figure~\ref{fig:f1}B).

However, computational redundancy alone does not indicate which sampling steps can omit a fresh model output without altering molecular outcomes. Molecular samples combine continuous coordinates with categorical atom types, and small deviations can alter inferred connectivity, stability, or validity. We therefore formulate a molecule-aware fresh-output scheduling problem: under a fixed fresh-output budget, choose when to compute a new model output while retaining every state update of the unmodified sampler. We introduce \emph{Fresh-or-Hold} (\method{}), a training-free method that uses calibration trajectories from the original dense sampler and molecular diagnostics to rank candidate reuse regions, then selects and freezes a schedule using disjoint validation samples. In our SemlaFlow setting, coordinate Euler steps with fixed predictions can be merged, but doing so changes stochastic atom-type transitions.

We evaluate \foh{} on five pretrained 3D molecular diffusion and flow-matching models using QM9 and GEOM-Drugs~\citep{ramakrishnan2014quantum,axelrod2022geom}. Across these settings, \foh{} reduces fresh-output computations by 22.6--66.8\%, with a mean absolute change of 0.52 percentage points in the primary stability and validity metrics. Our main contributions are summarized as follows:
\begin{itemize}
  \item We formulate molecule-aware scheduling of fresh model outputs for pretrained 3D molecular samplers, reusing the most recent output at hold steps while retaining every state update. To our knowledge, this is the first systematic cross-model study of this execution mode across molecular diffusion and flow-matching generators.
  \item We introduce the calibration-margin evaluation ratio (CMER), a molecule-aware score that ranks candidate regions by reuse risk estimated from calibration trajectories generated by the original dense sampler and guides fixed-budget schedule selection without retraining or online adaptation.
  \item Across five generators on QM9 and GEOM-Drugs, \foh{} cuts fresh-output computations by 22.6--66.8\% with at most 1.79-percentage-point changes in the primary stability and validity metrics. Matched controls reveal model-dependent scheduling, and GAGA shows compatibility with model-specific acceleration.
\end{itemize}

\section{Related Work}

\paragraph{Stepwise molecular generators.}
Modern 3D molecular generators include equivariant diffusion models, latent diffusion models, graph-attention diffusion models, and flow-matching models~\citep{hoogeboom2022equivariant,xu2023geometric,le2023eqgatdiff,Irwin2024SemlaFlowE,lipman2022flow}. Despite different architectures, these samplers share a stepwise structure: compute a model output, then update the state.

\paragraph{Trajectory-level acceleration.}
Many acceleration methods reduce sampling cost by shortening the trajectory or changing the solver. DDIM and DPM-Solver are standard examples in diffusion sampling~\citep{song2020ddim,lu2022dpmsolver}. Molecular sampling strategies have also been revisited to improve generation quality and stability~\citep{Ni2025RevisitingSS,wan2026diffuse}. Molecular methods such as GAGA and MolTD exploit structure in the molecular generative path~\citep{qu2025gaga,zhang2026accelerating}, while SemlaFlow combines flow matching with equivariant optimal transport~\citep{Irwin2024SemlaFlowE}.

\paragraph{Model-output reuse and feature caching.}
Prior work reduces sampling cost by exploiting redundancy at different computational levels. Feature propagation has also been used to reduce redundant computation across neighboring video frames~\citep{Zhu2017DeepFF}. DeepCache and TeaCache reuse internal U-Net features or transformer residuals, while Predictive Feature Caching extends this idea to molecular generation by forecasting SE(3)-equivariant backbone features across solver steps~\citep{Ma2023DeepCacheAD,Liu2024TimestepET,sommer2025predictive}. More closely related, AdaptiveDiffusion retains every state update and reuses the previous noise prediction according to third-order differences among neighboring latent states, while SADA allocates step- and token-level sparsity using local ODE-trajectory stability~\citep{Ye2024TrainingFreeAD,Jiang2025SADASA}. These methods reduce computation based on local behavior across neighboring trajectory points without relating their decisions to the resulting final molecules. In molecular generation, however, small deviations can change inferred bonds, connectivity, stability, or validity. \foh{} instead ranks candidate reuse regions using molecular diagnostics typically referenced to the final molecules produced by calibration trajectories from the original dense sampler, directly linking fresh-output scheduling to properties of the final molecules.

\paragraph{Multi-rate and adaptive computation.}
Multi-rate integration updates slow and fast components on different schedules~\citep{Gear1980AutomaticMM,Constantinescu2012ExtrapolatedMM}, and adaptive computation changes neural effort across inputs or time~\citep{graves2016adaptive}. \foh{} uses a fixed schedule selected from calibration trajectories generated by the original dense sampler rather than an online adaptive policy.

\section{Method: Fresh-or-Hold}

\paragraph{Overview.}
Fresh-or-Hold (\method{}) targets the dominant per-step cost in the molecular samplers examined here: computing a fresh model output, which requires a complete network forward pass. At each sampling step, \emph{Fresh} computes a new model output, whereas \emph{Hold} reuses the most recent output; both execute the corresponding state update. We call the original sampler, which computes a fresh output at every step, the \textbf{dense sampler}, and its trajectory the \textbf{dense trajectory}.

The central challenge is to determine where Hold can be applied without materially changing the properties of the final molecule. The bound below formalizes why local similarity alone is insufficient: even a small reuse error can alter the final molecule if it propagates across a molecular-outcome boundary. \foh{} therefore estimates reuse risk offline from dense calibration trajectories. The calibration-margin evaluation ratio (CMER) typically compares local changes in molecular diagnostics with their remaining changes to the final molecule and ranks candidate reuse regions for each model--dataset pair. Candidate schedules constructed from these rankings are selected on disjoint development samples and frozen before final evaluation.

\subsection{Retained-Update Sampling}

As illustrated in Figure~\ref{fig:f1}C, standard molecular diffusion and flow-matching samplers alternate between computing a fresh model output and applying a state update. To describe both model families in a common formulation, we denote the model-output function with fixed pretrained parameters \(\theta\) by \(f_\theta\) and the corresponding original state-update rule by \(\Psi_i\). Let \(T\) be the number of state updates and \(x_i^D\) the molecular state at sampling step \(i\in\{0,\ldots,T-1\}\) on the dense trajectory. The dense sampler computes
\begin{equation}
  p_i^D=f_\theta(x_i^D,t_i),\qquad
  x_{i+1}^D=\Psi_i(x_i^D,p_i^D,\xi_i),
  \label{eq:dense}
\end{equation}
Here, \(D\) denotes the dense sampler; \(p_i^D\) is the model output supplied to the state update; \(t_i\) is the sampling time at step \(i\); and \(\xi_i\) denotes the stochastic term when present.

\foh{} defines a fixed binary fresh-output schedule
\begin{equation}
  z=(z_0,\ldots,z_{T-1}),\qquad z_i\in\{0,1\},
\end{equation}
where \(z_i=1\) denotes a \emph{fresh step} and \(z_i=0\) a \emph{hold step}. We require \(z_0=1\). Let \(x_i^z\) denote the state under schedule \(z\), and let \(\bar p_i^z\) denote the cached model output supplied to the original update rule:
\begin{equation}
  \begin{aligned}
    \bar p_i^z
    &=
    \begin{cases}
      f_\theta(x_i^z,t_i), & z_i=1,\\
      \bar p_{i-1}^z, & z_i=0,
    \end{cases}\\
    x_{i+1}^z
    &=\Psi_i(x_i^z,\bar p_i^z,\xi_i).
  \end{aligned}
  \label{eq:foh_update}
\end{equation}
At a hold step, \foh{} skips \(f_\theta\), reuses the most recent model output, and still applies \(\Psi_i\). Thus, \foh{} changes only the fresh-output schedule; the full update grid, timestep coefficients, stochastic terms, and update rule are retained. Let \(K(z)\) denote the number of fresh steps, equivalently the number of freshly computed model outputs, and let \(\operatorname{Reduction}(z)\) denote their relative reduction from the \(T\) fresh outputs of the dense sampler:
\begin{equation}
  \begin{aligned}
    K(z)
    &=\sum_{i=0}^{T-1}z_i,\\
    \operatorname{Reduction}(z)
    &=1-\frac{K(z)}{T}.
  \end{aligned}
  \label{eq:call_reduction}
\end{equation}
\foh{} stores only the latest model output, so its extra memory is constant in trajectory length. Its offline calibration changes neither \(f_\theta\), the architecture, nor the per-sample schedule at test time.

\paragraph{Why final-molecule information is needed.}
Let \(\mathcal X\) be the molecular state space, \(d_{\mathcal X}\) a metric on it, and \(g:\mathcal X\to\mathcal Y\) a map from a final molecular state to a discrete outcome such as inferred bonding, connectivity, or validity. We couple \foh{} and the dense sampler by using the same initial state and, when present, the same stochastic terms, and define their final-state deviation as \(e_T=d_{\mathcal X}(x_T^z,x_T^D)\). Probabilities and expectations below are taken over this coupled sampling randomness. We define the outcome margin as \(\gamma_g(x)=\inf_{x':\,g(x')\ne g(x)}d_{\mathcal X}(x,x')\). A changed molecular outcome therefore requires \(e_T\ge\gamma_g(x_T^D)\). For any margin threshold \(\eta>0\),
\begin{equation}
\begin{aligned}
  &\Pr[g(x_T^z)\ne g(x_T^D)]\\
  &\le
  \Pr[\gamma_g(x_T^D)\le\eta]
  +\frac{\mathbb E[e_T]}{\eta}.
\end{aligned}
\label{eq:outcome_bound}
\end{equation}
This bound identifies two sources of outcome change: the dense final molecule may lie close to an outcome boundary, or model-output reuse may accumulate into a large final-state deviation. The extended version bounds \(e_T\) using the output staleness introduced at hold steps and its propagation through subsequent state updates. Neighboring-state similarity neither reveals the first factor nor controls the second, motivating calibration against the final molecule.

\subsection{Molecular Calibration Using the Final Molecule}

Retained-update sampling defines how to reuse a model output, but not where reuse will preserve the final molecule. Molecular trajectories combine continuous coordinates with categorical atom features, and similar intermediate states may still yield different bonds, connectivity, stability, or validity. We therefore measure local changes relative to the final molecule produced by the dense sampler.

For each model--dataset pair, let \(\mathcal C\) be the set of dense calibration trajectories and \(\mathcal O\) the set of molecular diagnostics. For trajectory \(r\in\mathcal C\), diagnostic \(o\in\mathcal O\), and two consecutive recorded times \(t_{j-1}\) and \(t_j\), let \(O_{r,o}(t_j)\) be the recorded diagnostic and \(O_{r,o}^{\mathrm{final}}\) its value for the final molecule produced by the dense sampler. The diagnostics include molecule stability, atom stability, connectedness, validity, and related molecular quantities. With the distance \(d_o\) associated with diagnostic \(o\), we define the default calibration-margin evaluation ratio (CMER)
\begin{equation}
  \operatorname{CMER}_{r,j,o}
  =
  \frac{
    d_o\!\left(O_{r,o}(t_j),O_{r,o}(t_{j-1})\right)
  }{
    d_o\!\left(O_{r,o}^{\mathrm{final}},O_{r,o}(t_{j-1})\right)+\epsilon
  },
  \label{eq:cmer}
\end{equation}
where \(\epsilon>0\) prevents numerical division by zero.

The numerator measures the molecular change over the current interval, whereas the denominator measures the change that remains from the beginning of that interval to the final molecule. Their ratio expresses the local change relative to the molecular evolution that remains unresolved. This reference to the final molecule distinguishes CMER from criteria based only on adjacent latent states, model inputs, or intermediate features. Diagnostics, aggregation, and normalization may vary by model--dataset pair.

For each recorded interval, we aggregate the score across trajectories in \(\mathcal C\) and diagnostics in \(\mathcal O\):
\begin{equation}
  \rho_j
  =
  \max_{o\in\mathcal O}
  \operatorname{Quantile}_{0.95,r\in\mathcal C}
  \left[\operatorname{CMER}_{r,j,o}\right].
  \label{eq:cmer_q95}
\end{equation}
The high quantile reduces sensitivity to individual calibration trajectories, while the maximum prevents a small change in one diagnostic from masking a larger change in another.

\begin{figure*}[t]
  \centering
  \includegraphics[width=\textwidth]{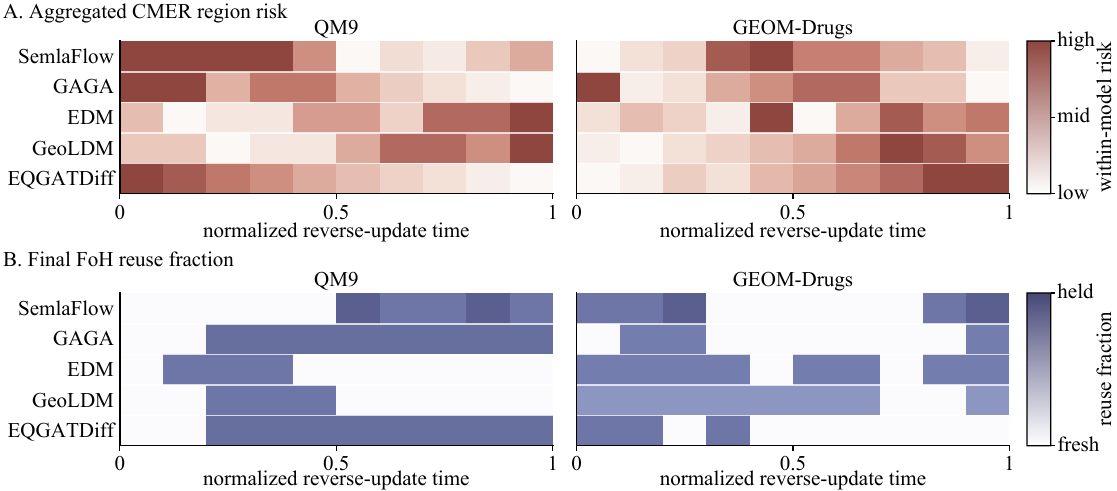}
\caption{Molecular calibration using the final molecule and frozen reuse patterns. (A) Aggregated CMER scores for QM9 and GEOM-Drugs; colors indicate relative risk within each model--dataset pair. (B) Reuse fractions of the corresponding frozen schedules. CMER ranks candidate regions.}
  \label{fig:cmer_atlas}
\end{figure*}

\foh{} maps the sampling axis to a fixed normalized ten-region partition \(\mathcal B=\{B_b\}_{b=1}^{10}\) for every model--dataset pair. Let \(I_j=[t_{j-1},t_j]\) denote a recorded interval. The score of region \(B_b\) is
\begin{equation}
  R_b
  =
  \max_{j:\,\operatorname{len}(I_j\cap B_b)>0}\rho_j.
  \label{eq:band_score}
\end{equation}
We rank regions by \(R_b\) within each model--dataset pair. The ranking reflects relative CMER scores and assumes no common scale across samplers. Lower-ranked regions are reuse candidates; it neither bounds counterfactual reuse error nor certifies molecular quality.

\subsection{Deterministic Candidate Schedules}

CMER determines where reuse may be considered, but it does not determine how many sampling steps should reuse a model output or how those steps should be arranged. \foh{} makes these decisions through a finite protocol fixed before development evaluation. The protocol fixes \(q\in\{0.25,0.50,0.75\}\), the within-pair CMER-rank quantile that determines the eligible regions, and \(A\in\{2,3,4,5\}\), the maximum number of consecutive hold steps. This cap limits error accumulation under prolonged output reuse, as observed in prior work~\citep{Ye2024TrainingFreeAD}. For a given \(q\), only regions at or below its rank quantile are eligible for hold steps; all others require a fresh model output.

These constraints induce the fresh-output budget. After removing the mandatory first fresh output, let the eligible steps form \(R\) maximal consecutive intervals of lengths \(\ell_1,\ldots,\ell_R\). An interval of length \(\ell_r\) can contain at most
\begin{equation}
  h_A(\ell_r)
  =
  \ell_r-\left\lfloor\frac{\ell_r}{A+1}\right\rfloor
\end{equation}
hold steps. The maximum number of hold steps and the corresponding fresh-output count are therefore
\begin{align}
  H_{\max}(q,A)
  &=
  \sum_{r=1}^{R}
  \left[
    \ell_r-\left\lfloor\frac{\ell_r}{A+1}\right\rfloor
  \right],
  \nonumber\\
  K(q,A)
  &=T-H_{\max}(q,A).
  \label{eq:induced_budget}
\end{align}
Thus \(K\) is produced by the predefined eligibility and reuse constraints rather than assigned separately to each model after inspecting final results.

For each \((q,A)\), \foh{} constructs schedules with the same induced \(K\) using a placement family \(f\in\mathcal F=\{\mathrm{loc},\mathrm{dist},\mathrm{risk}\}\), whose members are the three deterministic objectives below; full construction details are provided in the extended version. \emph{Localized placement} concentrates hold steps within the shortest feasible span of whole regions, then minimizes the largest and total hold-region risk. \emph{Distributed placement} uses prefix discrepancy to encourage uniform temporal spacing of hold steps subject to eligibility constraints. Let \(h_i=\sum_{j=0}^{i}(1-z_j)\) be the number of hold steps through step \(i\). The cumulative prefix discrepancy is
\begin{equation}
  J_{\mathrm{dist}}(z)
  =
  \sum_{i=0}^{T-1}
  \left|h_iT-(T-K)(i+1)\right|.
  \label{eq:distributed_objective}
\end{equation}
\emph{Risk-minimizing placement} first minimizes the largest CMER rank assigned to any hold step, then the accumulated rank, and finally the realized maximum reuse length.

We construct feasible schedules by dynamic programming under the eligibility, fresh-output-count, and reuse-length constraints. Deterministic tie-breaking yields at most one schedule for each \((q,A,f)\). Duplicate schedules from different configurations are retained only once for development evaluation.

\subsection{Quality-First Selection and Freezing}

The preceding construction yields a finite candidate set for each model--dataset pair. We then conduct a small-scale development evaluation to select a quality-first schedule from this set. We rank candidates by the \textbf{worst-case diagnostic change} across molecule stability, atom stability, connectedness, and chemical validity when available. This criterion prevents an improvement in one molecular property from offsetting a larger degradation in another. Let \(\mathcal M\) denote these molecular diagnostics. For a candidate schedule \(s\), \(K(s)\) denotes its number of fresh model outputs, \(\widehat M_m(s)\) its empirical score for diagnostic \(m\in\mathcal M\), and \(\widehat M_m^{\mathrm{dense}}\) the corresponding score of the dense reference. We define
\begin{equation}
  w(s)
  =
  \min_{m\in\mathcal M}
  100\left[
    \widehat M_m(s)-\widehat M_m^{\mathrm{dense}}
  \right].
  \label{eq:maximin_quality}
\end{equation}
Thus, \(w(s)\) is the worst development-set change in percentage points, and larger values are preferred.

We construct a Pareto frontier over the number of fresh model outputs \(K(s)\) and the worst diagnostic change \(w(s)\). A candidate is dominated if another candidate uses no more fresh outputs, has no smaller \(w\), and is strictly better in at least one quantity. Among Pareto-optimal schedules, we maximize \(w(s)\), breaking ties by maximizing the mean diagnostic change. After development selection, the selected schedule is frozen and applied unchanged during final evaluation.

\begin{table*}[t]
\centering
\begingroup
\small
\setlength{\tabcolsep}{0.45mm}
\begin{tabular}{@{}lcccccccc@{}}
\toprule
& \multicolumn{4}{c}{\textbf{Efficiency}} & \multicolumn{4}{c}{\textbf{Generation performance}} \\
\cmidrule(lr){2-5}\cmidrule(l){6-9}
\multicolumn{1}{l}{\shortstack[l]{\textbf{Model}\\\strut}}
& \multicolumn{1}{c}{\shortstack{\textbf{Fresh}\\\textbf{outputs}}}
& \multicolumn{1}{c}{\shortstack{\textbf{Red.}\\\strut}}
& \multicolumn{1}{c}{\shortstack{\textbf{Time}\\\textbf{(s/mol)}}}
& \multicolumn{1}{c}{\shortstack{\textbf{Speedup}\\\strut}}
& \multicolumn{1}{c}{\shortstack{\textbf{Mol. stability}\\\textbf{(\%)}}}
& \multicolumn{1}{c}{\shortstack{\textbf{Mol. \(\boldsymbol{\Delta}\)}\\\textbf{[95\% CI]}}}
& \multicolumn{1}{c}{\shortstack{\textbf{Atom stability}\\\textbf{(\%)}}}
& \multicolumn{1}{c}{\shortstack{\textbf{Atom \(\boldsymbol{\Delta}\)}\\\textbf{[95\% CI]}}} \\
\midrule
SemlaFlow & 100 & -- & 0.089 & -- & 77.84 & -- & 96.993 & -- \\
\rowcolor{fohrow}
SemlaFlow + \method{} & 58 & 42.0\% & 0.056 & \(1.589\times\) & 78.20 & \(+0.36\;[-0.79,+1.51]\) & 97.044 & \(+0.05\;[-0.11,+0.23]\) \\
\addlinespace[1pt]
GAGA & 550 & -- & 0.615 & -- & 85.79 & -- & 98.849 & -- \\
\rowcolor{fohrow}
GAGA + \method{} & 183 & 66.7\% & 0.229 & \(2.693\times\) & 84.00 & \(-1.79\;[-2.78,-0.80]\) & 98.672 & \(-0.18\;[-0.28,-0.08]\) \\
\addlinespace[1pt]
EDM & 1000 & -- & 0.970 & -- & 81.14 & -- & 98.339 & -- \\
\rowcolor{fohrow}
EDM + \method{} & 760 & 24.0\% & 0.760 & \(1.277\times\) & 80.95 & \(-0.19\;[-1.28,+0.90]\) & 98.310 & \(-0.03\;[-0.14,+0.10]\) \\
\addlinespace[1pt]
GeoLDM & 1000 & -- & 1.017 & -- & 89.30 & -- & 98.855 & -- \\
\rowcolor{fohrow}
GeoLDM + \method{} & 760 & 24.0\% & 0.795 & \(1.279\times\) & 89.97 & \(+0.67\;[-0.18,+1.52]\) & 98.926 & \(+0.07\;[-0.03,+0.17]\) \\
\addlinespace[1pt]
EQGATDiff & 500 & -- & 0.522 & -- & 98.81 & -- & 99.928 & -- \\
\rowcolor{fohrow}
EQGATDiff + \method{} & 166 & 66.8\% & 0.181 & \(2.880\times\) & 98.43 & \(-0.38\;[-0.71,-0.06]\) & 99.902 & \(-0.026\;[-0.045,-0.004]\) \\
\bottomrule
\end{tabular}
\endgroup
\caption{QM9 sampling efficiency. Stability is measured on 10k molecules. Red.\ is the percentage of fresh calls saved. Stability deltas are \method{} minus baseline (percentage points, 95\% CI).}
\label{tab:qm9_selected}
\label{tab:walltime}
\end{table*}

\section{Experiments}

We evaluate the generation quality and sampling efficiency of \foh{}. We measure sampler wall-clock time on a single NVIDIA RTX 3090 GPU.

\begin{table*}[t]
\centering
\begingroup
\small
\setlength{\tabcolsep}{0.75mm}
\begin{tabular}{@{}lccccccc@{}}
\toprule
& \multicolumn{4}{c}{\textbf{Efficiency}} & \multicolumn{3}{c}{\textbf{Final-molecule diagnostics}} \\
\cmidrule(lr){2-5}\cmidrule(l){6-8}
\multicolumn{1}{l}{\shortstack[l]{\textbf{Model}\\\strut}}
& \multicolumn{1}{c}{\shortstack{\textbf{Fresh}\\\textbf{outputs}}}
& \multicolumn{1}{c}{\shortstack{\textbf{Red.}\\\strut}}
& \multicolumn{1}{c}{\shortstack{\textbf{Time}\\\textbf{(s/mol)}}}
& \multicolumn{1}{c}{\shortstack{\textbf{Speedup}\\\strut}}
& \multicolumn{1}{c}{\shortstack{\textbf{Validity}\\\textbf{(\%)}}}
& \multicolumn{1}{c}{\shortstack{\textbf{Validity \(\boldsymbol{\Delta}\)}\\\textbf{[95\% CI]}}}
& \multicolumn{1}{c}{\shortstack{\textbf{Unique}\\\textbf{(\%)}}} \\
\midrule
EQGATDiff & 500 & -- & 3.018 & -- & 85.62 & -- & 100.00 \\
\rowcolor{fohrow}
EQGATDiff + \method{} & 380 & 24.0\% & 2.322 & \(1.300\times\) & 85.56 & \(-0.06\;[-1.03,+0.91]\) & 100.00 \\
\addlinespace[1pt]
EDM & 1000 & -- & 13.085 & -- & 96.94 & -- & 100.00 \\
\rowcolor{fohrow}
EDM + \method{} & 400 & 60.0\% & 5.239 & \(2.498\times\) & 96.55 & \(-0.39\;[-0.88,+0.10]\) & 100.00 \\
\addlinespace[1pt]
GeoLDM & 1000 & -- & 1.463 & -- & 99.39 & -- & 100.00 \\
\rowcolor{fohrow}
GeoLDM + \method{} & 467 & 53.3\% & 0.792 & \(1.847\times\) & 99.49 & \(+0.10\;[-0.11,+0.31]\) & 100.00 \\
\addlinespace[1pt]
GAGA & 650 & -- & 1.560 & -- & 26.49 & -- & 100.00 \\
\rowcolor{fohrow}
GAGA + \method{} & 503 & 22.6\% & 1.253 & \(1.245\times\) & 27.77 & \(+1.28\;[+0.05,+2.51]\) & 100.00 \\
\addlinespace[1pt]
SemlaFlow & 100 & -- & 0.311 & -- & 82.76 & -- & 100.00 \\
\rowcolor{fohrow}
SemlaFlow + \method{} & 58 & 42.0\% & 0.184 & \(1.684\times\) & 82.74 & \(-0.02\;[-1.07,+1.03]\) & 100.00 \\
\bottomrule
\end{tabular}
\endgroup
\caption{GEOM-Drugs sampling efficiency with frozen schedules. Quality is measured on 10k reconstructed molecules. Red.\ is the percentage of fresh calls saved. Validity deltas are \method{} minus baseline (percentage points, 95\% CI). Unique is the percentage of valid molecules that are distinct.}
\label{tab:drug_audit}
\label{tab:app_drug_walltime}
\end{table*}

\begin{table*}[t]
\centering
\begingroup
\small
\setlength{\tabcolsep}{0.45mm}
\begin{tabular*}{\textwidth}{@{\extracolsep{\fill}}lcccccccc@{}}
\toprule
 & \multicolumn{4}{c}{QM9} & \multicolumn{4}{c}{GEOM-Drugs} \\
\cmidrule(lr){2-5}\cmidrule(lr){6-9}
 & \multicolumn{2}{c}{\foh{}} & \multicolumn{2}{c}{AdaptiveDiffusion} & \multicolumn{2}{c}{\foh{}} & \multicolumn{2}{c}{AdaptiveDiffusion} \\
\cmidrule(lr){2-3}\cmidrule(lr){4-5}\cmidrule(lr){6-7}\cmidrule(lr){8-9}
Model & Red. & Validity (\%) & Red. & Validity (\%) & Red. & Validity (\%) & Red. & Validity (\%) \\
\midrule
SemlaFlow & \textbf{42.0\%} & 84.96 & 6.82\% & 85.35 & \textbf{42.0\%} & 82.03 & 7.60\% & 82.52 \\
GAGA & \textbf{66.7\%} & 94.04 & 9.96\% & 94.92 & 22.6\% & 25.49 & \textbf{23.79\%} & 26.76 \\
EDM & \textbf{24.0\%} & 90.92 & 10.78\% & 91.80 & \textbf{60.0\%} & 97.56 & 23.95\% & 96.48 \\
GeoLDM & \textbf{24.0\%} & 92.87 & 8.01\% & 94.53 & \textbf{53.3\%} & 99.32 & 12.76\% & 99.61 \\
EQGATDiff & \textbf{66.8\%} & 99.02 & 3.72\% & 98.83 & \textbf{24.0\%} & 85.06 & 4.40\% & 86.33 \\
\bottomrule
\end{tabular*}
\endgroup
\caption{\foh{} versus our implementation of AdaptiveDiffusion's online reuse criterion. We reran each method with 1,024 samples per setting, using seeds distinct from those in the main experiments.}
\label{tab:adaptive_comparison}
\end{table*}

\subsection{Experimental Setup}

\paragraph{Datasets.}
We evaluate on two widely used molecular datasets, QM9~\citep{ramakrishnan2014quantum} and GEOM-Drugs~\citep{axelrod2022geom}. QM9 contains small organic molecules with up to nine heavy atoms, whereas GEOM-Drugs contains larger, more flexible drug-like molecules and offers a harder generation benchmark.

\paragraph{Schedules and baselines.}
We select four representative pretrained 3D molecular generators: EDM~\citep{hoogeboom2022equivariant}, GeoLDM~\citep{xu2023geometric}, EQGATDiff~\citep{le2023eqgatdiff}, and SemlaFlow~\citep{Irwin2024SemlaFlowE}, covering equivariant, latent, and graph-attention diffusion as well as flow matching. We further include EDM-based GAGA~\citep{qu2025gaga}, a recent model-specific molecular acceleration method, to assess compatibility with such acceleration strategies. For each method, we compare \foh{} with the original sampler on 10k samples. For each model--dataset pair, we use the available diagnostics on \(N=64\) molecules to screen candidates and select the quality-first schedule, then check it on \(N=256\) molecules.

\paragraph{Evaluation metrics.}
Across two widely used molecular benchmarks and five representative models, we evaluate \foh{} using three groups of metrics. For generation quality, we report atom and molecule stability on QM9~\citep{hoogeboom2022equivariant}, together with reconstructed validity and uniqueness on GEOM-Drugs~\citep{10.3389/fphar.2020.565644,brown2019guacamol}. Stability measures atom- and molecule-level chemical consistency, while validity and uniqueness assess whether generated molecules are chemically valid and nonduplicate. These metrics quantify quality retention relative to the original sampler. We apply identical reconstruction rules to dense and FoH samples within each model, using distance-based bond-order inference for GAGA on GEOM-Drugs. For sampling efficiency, we report fresh-output reduction and sampler wall-clock time; nonexclusive CPU and GPU use may produce contention-driven measurements beyond the expected range. Supplementary distribution metrics include FCD~\citep{preuer2018fcd}, ring-count Wasserstein distance, Morgan-fingerprint MMD~\citep{morgan1965generation,li2021structure}, canonical SMILES identity~\citep{weininger1988smiles,reboul2025improving}, and Bemis--Murcko scaffold statistics~\citep{bemis1996properties}.

\subsection{Results and Analysis}

\paragraph{Reuse risk depends on the model and dataset.}
Figure~\ref{fig:cmer_atlas} gives the empirical basis for model-specific schedules. The within-pair CMER rankings of normalized trajectory regions differ across models and between QM9 and GEOM-Drugs. The frozen schedules consequently place hold steps in different trajectory regions rather than following a fixed temporal pattern or uniform thinning rule.

\paragraph{Quantitative performance.}
We evaluate \foh{} across five molecular generators on QM9 and GEOM-Drugs. As shown in Tables~\ref{tab:qm9_selected} and~\ref{tab:drug_audit}, \foh{} reduces fresh-output computations by 24.0\%--66.8\% on QM9 and 22.6\%--60.0\% on GEOM-Drugs. Despite these reductions, the largest absolute changes in molecule and atom stability on QM9 are 1.79 and 0.18 percentage points, respectively. On GEOM-Drugs, reconstructed validity changes remain within 1.28 percentage points, and all valid molecules are unique. The supplementary distribution diagnostics show small shifts on QM9 and more model-dependent shifts on GEOM-Drugs. The selected schedules differ across model--dataset pairs, while the retained-update execution rule remains unchanged. Overall, \foh{} consistently reduces fresh-output computations across heterogeneous samplers with small changes in the molecular-quality metrics.

\subsection{Ablation Studies}

We ablate \foh{} from three aspects: retaining state updates, CMER-guided placement, and comparisons with reduced-step and online adaptive baselines.

\begin{figure*}[t]
\centering
\includegraphics[width=\textwidth]{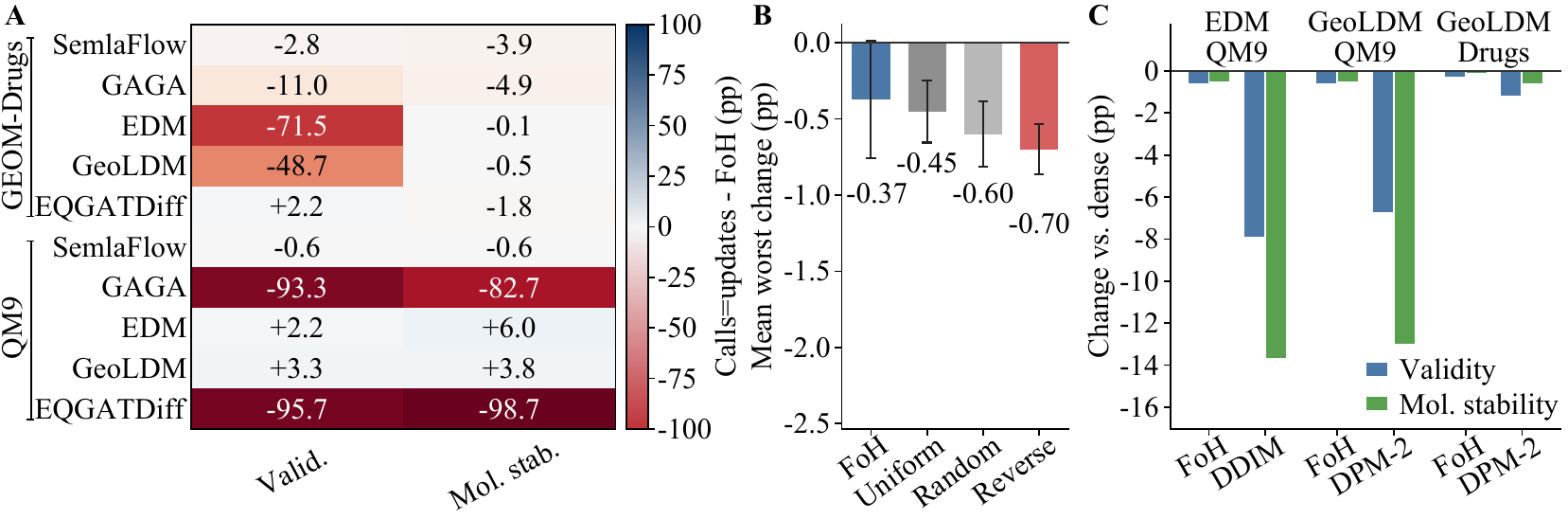}
\caption{Ablations use new seeds. (A) Removing updates at hold steps. (B) Worst change across ten model--dataset pairs at matched budgets (mean \(\pm\) SE). (C) FoH, DDIM and second-order DPM-Solver with matched seeds and network call counts.}
\label{fig:ablation}
\end{figure*}

\begin{figure}[t]
\centering
\includegraphics[width=\columnwidth]{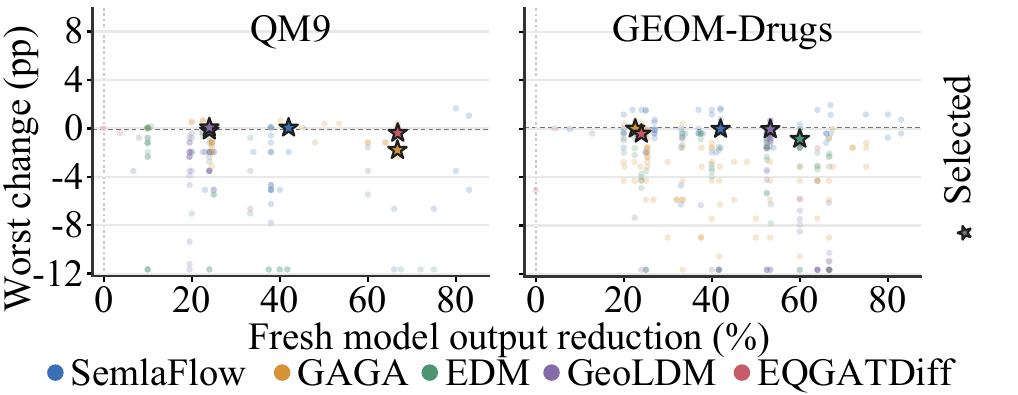}
\caption{Worst diagnostic change vs. fresh-output reduction. To highlight variation near zero, some extreme values are omitted or clipped for display.}
\label{fig:reduction_worst}
\end{figure}

Removing state updates at the same hold steps degrades molecular quality in most settings, sometimes severely, supporting retention of the original state-update sequence (Figure~\ref{fig:ablation}A). At matched budgets, \foh{} has the least negative mean worst change (\(-0.37\) points), compared with uniform (\(-0.45\)), random (\(-0.60\)), and reverse-CMER placement (\(-0.70\)), although uncertainty overlaps across controls (Figure~\ref{fig:ablation}B). With matched seeds and fresh-output counts, \method{} shows smaller drops in both metrics than the corresponding reduced-step baseline in all three settings (Figure~\ref{fig:ablation}C). Our online reuse baseline based on AdaptiveDiffusion~\citep{Ye2024TrainingFreeAD} also achieves a smaller reduction than \foh{} in nine of ten settings (Table~\ref{tab:adaptive_comparison}).

\section{Discussion}

\foh{}'s CMER-guided search returns one feasible schedule rather than a guaranteed optimum. Unexpectedly, larger reductions in fresh-output computations do not necessarily cause greater quality loss; some schedules even improve metrics (Figure~\ref{fig:reduction_worst}). SemlaFlow illustrates this on GEOM-Drugs: despite the largest distributional shift, \foh{} improves molecule and atom stability, consistent with avoiding fresh outputs that may steer dense trajectories toward less stable molecules. This suggests substantial redundancy in molecular sampling trajectories. Whether such gains arise from trajectory geometry, error cancellation, final-molecule robustness, or other properties of the generative dynamics remains open. We hope this finding motivates further study of redundancy and fresh-output scheduling in molecular generation.

We conservatively restricted reuse to low-CMER regions. Reuse tolerance in other regions may explain the small gap to uniform. As an exploratory stress test, we cut calls until uniform degraded sharply, then placed holds by CMER at the same budget. At these tighter budgets, across ten settings (63.8\% mean call savings), worst drops averaged 1.657 pp (uniform) and 0.569 pp (FoH).

\section{Conclusion}
\foh{} separates fresh-output computation from molecular state updates through molecule-aware calibration, retaining every update while reusing the latest output. Across five diffusion and flow-matching generators, it reduces fresh-output computations with small changes in primary molecular diagnostics. The results reveal operation-level redundancy and establish fresh-output scheduling as a practical, training-free route to efficient 3D molecular generation.

\section*{Acknowledgments}
This work was supported by NSFC (Grant Nos. 62402120 to C.M. and 62472102 to B.Y.). The computations in this research were performed using the CFFF platform of Fudan University.

\bibliography{bib}

\end{document}

\twocolumn[{
\begin{minipage}{\textwidth}
\centering
{\large\bfseries Supplementary Material\par}
\medskip
{\fontsize{15}{18}\selectfont\bfseries Do 3D Molecular Samplers Need a Neural Network Output at Every Step?\par}
\medskip
{\normalsize Xudong Xu, Jiawen Zou, Jiaqi Wang, Anqi Yu, Zhongyao Wang,\\
Dayi Song, Ri Cheng, Chenxi Ma\(^{*}\), Weimin Tan\(^{*}\), Bo Yan\(^{*}\)\par}
\smallskip
{\small College of Computer Science and Artificial Intelligence, Shanghai Key Laboratory of Intelligent Information Processing\par
Fudan University, Shanghai, China\quad \(^{*}\)Corresponding authors\par}
\medskip
\begingroup
\setlength{\tabcolsep}{3pt}
\renewcommand{\arraystretch}{1.02}
\begin{tabular*}{\linewidth}{@{\extracolsep{\fill}}llrrrrrrr@{}}
\toprule
& & & \multicolumn{2}{c}{Distinct / retained} & \multicolumn{4}{c}{Distribution metrics relative to dense sampling} \\
\cmidrule(lr){4-5}\cmidrule(l){6-9}
Dataset & Model & \(T\!\to\!K\) & Dense & FoH & FCD & Morgan \(\mathrm{MMD}^2\) & Ring \(W_1\) & Scaffold \(L_1\) \\
\midrule
QM9 & SemlaFlow & \(100\!\to\!58\) & 8083/8445 & 8141/8508 & 0.0698 & \(-6.67\times10^{-5}\) & 0.0314 & 0.6416 \\
 & GAGA & \(550\!\to\!183\) & 9191/9486 & 9161/9402 & 0.0644 & \(-7.40\times10^{-6}\) & 0.0299 & 0.8092 \\
 & EDM & \(1000\!\to\!760\) & 8987/9129 & 9044/9160 & 0.0817 & \(-2.97\times10^{-5}\) & 0.0219 & 0.6796 \\
 & GeoLDM & \(1000\!\to\!760\) & 9160/9330 & 9217/9398 & 0.0731 & \(3.89\times10^{-5}\) & 0.0259 & 0.6598 \\
 & EQGATDiff & \(500\!\to\!166\) & 9676/9905 & 9658/9877 & 0.0592 & \(1.07\times10^{-4}\) & 0.0482 & 0.6367 \\
\midrule
GEOM-Drugs & SemlaFlow & \(100\!\to\!58\) & 8276/8276 & 8274/8274 & 2.6703 & \(3.92\times10^{-3}\) & 0.2217 & 1.7576 \\
 & GAGA & \(650\!\to\!503\) & 2649/2649 & 2777/2777 & 0.3450 & \(-3.50\times10^{-5}\) & 0.0254 & 1.4889 \\
 & EDM & \(1000\!\to\!400\) & 9694/9694 & 9655/9655 & 0.0826 & \(4.44\times10^{-5}\) & 0.0760 & 1.4726 \\
 & GeoLDM & \(1000\!\to\!467\) & 9939/9939 & 9949/9949 & 0.0694 & \(1.00\times10^{-5}\) & 0.0394 & 1.5759 \\
 & EQGATDiff & \(500\!\to\!380\) & 8562/8562 & 8556/8556 & 0.3506 & \(1.71\times10^{-4}\) & 0.0406 & 1.8030 \\
\bottomrule
\end{tabular*}
\endgroup
\captionof{table}{\textbf{Distribution diagnostics for the samples in Tables 1 and 2.}
\(T\) and \(K\) count fresh model outputs per molecule for dense sampling and FoH. Each fraction gives the number of distinct canonical SMILES among all retained samples in that group.}\label{tab:dist}
\end{minipage}
\medskip
}]
\supphead{Distribution diagnostics}
For each setting, we compared one FoH run of 10,000 samples with four pooled dense runs of 2,500 samples each.

\smallskip
Both groups used the same reconstruction rules, including distance-based bond orders for GAGA on GEOM-Drugs. We retained valid molecules and required connectivity for SemlaFlow on QM9. Canonical SMILES identify duplicates within each group.

\smallskip
All retained samples, including duplicates, contribute to the Fr\'echet ChemNet distance (FCD), ring-count Wasserstein distance (\(W_1\)) and sum of absolute differences in relative Bemis--Murcko scaffold frequencies (\(L_1\)).

\smallskip
For squared maximum mean discrepancy (\(\mathrm{MMD}^2\)), we used a Tanimoto kernel on 2,048-bit Morgan fingerprints of radius 2. We selected 2,500 retained samples per group, balancing seeds and ranking samples within each seed by SHA-256 hash. Excluding self-pairs allows negative estimates.

\supphead{Molecular quality}
FCD ranged from 0.0592 to 0.0817 on QM9 and from 0.0694 to 2.6703 on GEOM-Drugs. SemlaFlow had the largest FCD on GEOM-Drugs. In this setting, we assessed stability from predicted bonds on all 10,000 samples per group. Molecule and atom stability were 8.37 and 0.86 percentage points higher with FoH, respectively.

\smallskip
The mean absolute change across the ten settings was 0.52 percentage points. We used molecule stability on QM9 and reconstructed validity on GEOM-Drugs.

\newpage
\setlength{\abovedisplayskip}{3pt}
\setlength{\belowdisplayskip}{3pt}
\setlength{\belowdisplayshortskip}{4pt}
\supphead{Error propagation}
Include any cache needed for readout in the state. Under the coupling in Eq.~(5), define
\[
 e_i=d_X(x_i^z,x_i^D),\quad
 s_i=\|\bar p_i^z-f_\theta(x_i^z,t_i)\|.
\]
At fixed noise, assume \(\Psi_i\) is Lipschitz in state and output with constants \(a_i,b_i\), respectively, and \(f_\theta(\cdot,t_i)\) is \(L_i\)-Lipschitz. Then \(\|\bar p_i^z-p_i^D\|\le s_i+L_i e_i\), so
\[
 e_{i+1}\le (a_i+b_iL_i)e_i+b_i s_i.
\]
Since \(e_0=0\) and \(s_i=0\) at fresh steps, iteration gives
\[
 e_T\le \sum_{i:z_i=0} b_i s_i
              \prod_{k=i+1}^{T-1}(a_k+b_kL_k).
\]

\supphead{Schedule construction}\begingroup\setlength{\parskip}{0pt}
On GEOM-Drugs, GAGA, EDM and GeoLDM use the median positive change in each diagnostic as a floor for the CMER denominator. On QM9, EQGATDiff uses normalized local margins.

For zero-based CMER midrank \(r\) among ten regions, we use \(\lfloor10^6r/9+0.5\rfloor\). We include ties at the \(\lceil10q\rceil\)-th smallest rank. Step zero is fresh.

The dynamic program tracks total holds and current run length (cap \(A\)). In each state, the risk rule minimizes peak rank over holds, rank sum, longest hold run and binary prefix (\(0\) for hold), in order. Distributed placement inserts the discrepancy in Eq.~(11) after peak rank.

Localized placement uses the risk rule in the shortest feasible spans of whole regions, ordered by peak rank, rank sum, start index and binary schedule. We remove duplicates before screening.
\par\endgroup\onecolumn
\noindent\begin{minipage}{\linewidth}
\noindent{\large\bfseries Paired molecular structures}\par\bigskip
\noindent
\begin{minipage}[t]{0.485\linewidth}
\centering\small
\textbf{QM9 \(\cdot\) SemlaFlow}\par\smallskip
\setlength{\tabcolsep}{0pt}\begin{tabular*}{\linewidth}{@{\extracolsep{\fill}}ccccc@{}}
\toprule Slot & Dense & FoH & MCS & Tanimoto \\
\midrule
18 & \raisebox{-0.46\height}{\includegraphics[width=80pt]{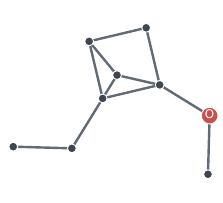}} & \raisebox{-0.46\height}{\includegraphics[width=80pt]{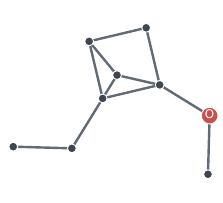}} & 1.00 & 1.00 \\\noalign{\vskip 6pt}
39 & \raisebox{-0.46\height}{\includegraphics[width=80pt]{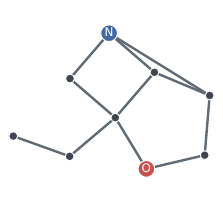}} & \raisebox{-0.46\height}{\includegraphics[width=80pt]{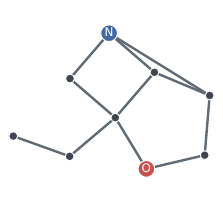}} & 1.00 & 1.00 \\\noalign{\vskip 6pt}
32 & \raisebox{-0.46\height}{\includegraphics[width=80pt]{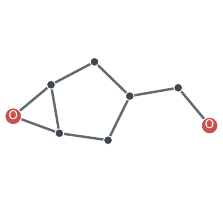}} & \raisebox{-0.46\height}{\includegraphics[width=80pt]{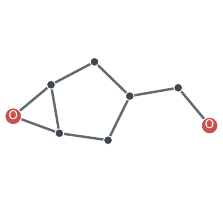}} & 1.00 & 1.00 \\\noalign{\vskip 6pt}
\end{tabular*}
\end{minipage}\hfill%
\begin{minipage}[t]{0.485\linewidth}
\centering\small
\textbf{QM9 \(\cdot\) EDM}\par\smallskip
\setlength{\tabcolsep}{0pt}\begin{tabular*}{\linewidth}{@{\extracolsep{\fill}}ccccc@{}}
\toprule Slot & Dense & FoH & MCS & Tanimoto \\
\midrule
2 & \raisebox{-0.46\height}{\includegraphics[width=80pt]{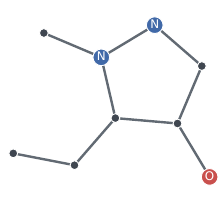}} & \raisebox{-0.46\height}{\includegraphics[width=80pt]{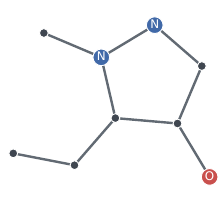}} & 1.00 & 1.00 \\\noalign{\vskip 6pt}
47 & \raisebox{-0.46\height}{\includegraphics[width=80pt]{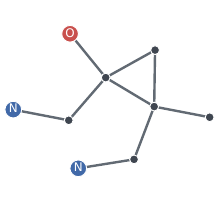}} & \raisebox{-0.46\height}{\includegraphics[width=80pt]{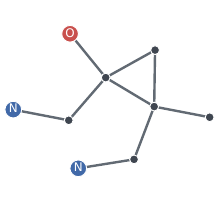}} & 1.00 & 1.00 \\\noalign{\vskip 6pt}
36 & \raisebox{-0.46\height}{\includegraphics[width=80pt]{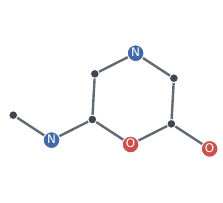}} & \raisebox{-0.46\height}{\includegraphics[width=80pt]{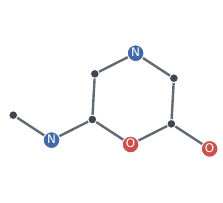}} & 1.00 & 1.00 \\\noalign{\vskip 6pt}
\end{tabular*}
\end{minipage}\par
\bigskip\par
\begin{minipage}[t]{0.485\linewidth}
\centering\small
\textbf{GEOM-Drugs \(\cdot\) GAGA}\par\smallskip
\setlength{\tabcolsep}{0pt}\begin{tabular*}{\linewidth}{@{\extracolsep{\fill}}ccccc@{}}
\toprule Slot & Dense & FoH & MCS & Tanimoto \\
\midrule
33 & \raisebox{-0.46\height}{\includegraphics[width=80pt]{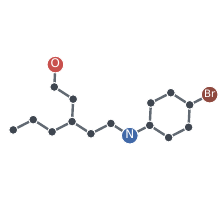}} & \raisebox{-0.46\height}{\includegraphics[width=80pt]{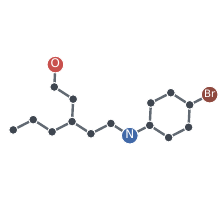}} & 1.00 & 1.00 \\\noalign{\vskip 6pt}
19 & \raisebox{-0.46\height}{\includegraphics[width=80pt]{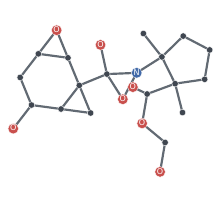}} & \raisebox{-0.46\height}{\includegraphics[width=80pt]{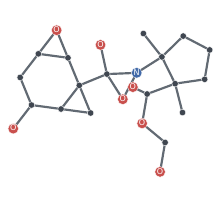}} & 1.00 & 1.00 \\\noalign{\vskip 6pt}
35 & \raisebox{-0.46\height}{\includegraphics[width=80pt]{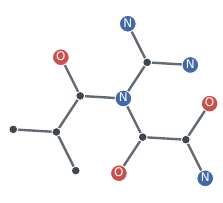}} & \raisebox{-0.46\height}{\includegraphics[width=80pt]{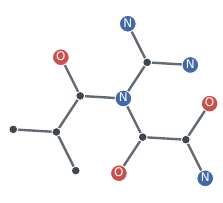}} & 1.00 & 1.00 \\\noalign{\vskip 6pt}
\end{tabular*}
\end{minipage}\hfill%
\begin{minipage}[t]{0.485\linewidth}
\centering\small
\textbf{GEOM-Drugs \(\cdot\) GeoLDM}\par\smallskip
\setlength{\tabcolsep}{0pt}\begin{tabular*}{\linewidth}{@{\extracolsep{\fill}}ccccc@{}}
\toprule Slot & Dense & FoH & MCS & Tanimoto \\
\midrule
42 & \raisebox{-0.46\height}{\includegraphics[width=80pt]{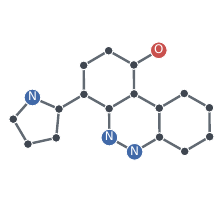}} & \raisebox{-0.46\height}{\includegraphics[width=80pt]{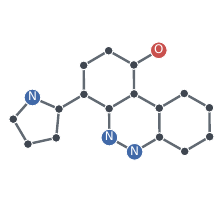}} & 1.00 & 1.00 \\\noalign{\vskip 6pt}
49 & \raisebox{-0.46\height}{\includegraphics[width=80pt]{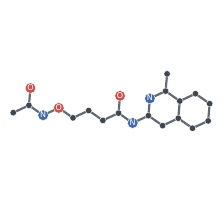}} & \raisebox{-0.46\height}{\includegraphics[width=80pt]{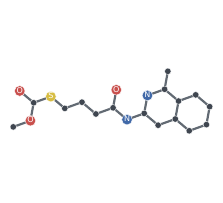}} & 0.77 & 0.65 \\\noalign{\vskip 6pt}
32 & \raisebox{-0.46\height}{\includegraphics[width=80pt]{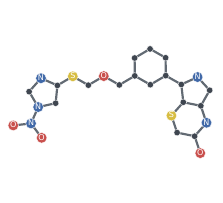}} & \raisebox{-0.46\height}{\includegraphics[width=80pt]{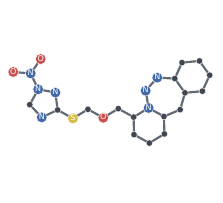}} & 0.62 & 0.32 \\\noalign{\vskip 6pt}
\end{tabular*}
\end{minipage}\par
\medskip
\captionof{figure}{Examples of reconstructed molecular graphs from paired dense and FoH runs.}\label{fig:pairs}
\end{minipage}\par